\RequirePackage{fix-cm}
\documentclass{article}
\usepackage{microtype}
\usepackage{graphicx}
\usepackage{booktabs}
\usepackage{multirow}
\usepackage{xurl}
\usepackage{hyperref}

\usepackage[preprint]{icml2026}
\makeatletter
\renewcommand{\Notice@String}{}
\makeatother
\usepackage{amsmath,amssymb,mathtools,amsthm}
\usepackage[capitalize,noabbrev]{cleveref}

\theoremstyle{remark}

\newcommand{\metasq}{\texorpdfstring{Meta$^2$}{Meta2}}

\usepackage{xcolor}
\usepackage{colortbl}
\usepackage{tabularx}
\usepackage{enumitem}
\usepackage{listings}
\usepackage[breakable,skins]{tcolorbox}

\definecolor{pNavy}{HTML}{1E3A5F}
\definecolor{pNavyFill}{HTML}{F8FAFC}
\definecolor{pNavyTitle}{HTML}{EBF1F8}

\definecolor{pTeal}{HTML}{1B5E5A}
\definecolor{pTealFill}{HTML}{F6FAFA}
\definecolor{pTealTitle}{HTML}{E6F3F2}

\definecolor{pBurgundy}{HTML}{7F2B2B}
\definecolor{pBurgundyFill}{HTML}{FDF8F8}
\definecolor{pBurgundyTitle}{HTML}{F7E8E8}

\definecolor{pText}{HTML}{1F2937}
\definecolor{pCode}{HTML}{1E3A5F}
\definecolor{pSlot}{HTML}{1D4ED8}
\definecolor{pParent}{HTML}{9A3412}
\definecolor{pRule}{HTML}{CBD5E1}
\definecolor{pBadgeBg}{HTML}{FFFFFF}

\newlist{plist}{itemize}{2}
\setlist[plist,1]{leftmargin=1.35em, itemsep=1pt, topsep=1.5pt, parsep=0pt, label=\textcolor{pNavy}{\textbullet}}
\setlist[plist,2]{leftmargin=1.25em, itemsep=0.8pt, topsep=1pt, parsep=0pt, label=\textcolor{pNavy}{--}}

\newtcolorbox{pschema}{
  blanker,
  borderline west={1.8pt}{0pt}{pRule},
  left=8pt,
  top=2pt,
  bottom=2pt,
  before skip=4pt,
  after skip=2pt,
  fontupper=\footnotesize\ttfamily\color{pText},
  breakable,
}

\newtcolorbox{promptbox}[2][]{
  enhanced,
  breakable,
  pad at break=2mm,
  lines before break=3,
  colback=pNavyFill,
  colframe=pNavy,
  colbacktitle=pNavyTitle,
  coltitle=pNavy,
  boxrule=0.55pt,
  leftrule=2.4pt,
  titlerule=0.45pt,
  arc=2.5pt,
  left=9pt,
  right=9pt,
  top=5.5pt,
  bottom=5.5pt,
  toptitle=3.5pt,
  bottomtitle=3.5pt,
  before skip=7pt,
  after skip=7pt,
  fonttitle=\small\bfseries,
  fontupper=\footnotesize\color{pText}\setlength{\parskip}{2.2pt},
  title={#2},
  #1
}

\newtcolorbox{contextbox}[2][]{
  enhanced,
  breakable=false,
  colback=pTealFill,
  colframe=pTeal,
  colbacktitle=pTealTitle,
  coltitle=pTeal,
  boxrule=0.55pt,
  leftrule=2.4pt,
  titlerule=0.45pt,
  arc=2.5pt,
  left=9pt,
  right=9pt,
  top=5.5pt,
  bottom=5.5pt,
  toptitle=3.5pt,
  bottomtitle=3.5pt,
  before skip=7pt,
  after skip=7pt,
  fonttitle=\small\bfseries,
  fontupper=\footnotesize\color{pText}\setlength{\parskip}{2.2pt},
  title={#2},
  #1
}

\newtcolorbox{repairbox}[2][]{
  enhanced,
  breakable=false,
  colback=pBurgundyFill,
  colframe=pBurgundy,
  colbacktitle=pBurgundyTitle,
  coltitle=pBurgundy,
  boxrule=0.55pt,
  leftrule=2.4pt,
  titlerule=0.45pt,
  arc=2.5pt,
  left=9pt,
  right=9pt,
  top=6pt,
  bottom=6pt,
  toptitle=4pt,
  bottomtitle=4pt,
  before skip=8pt,
  after skip=8pt,
  fonttitle=\small\bfseries,
  fontupper=\footnotesize\color{pText}\setlength{\parskip}{3pt},
  title={#2},
  #1
}

\definecolor{pyKw}{HTML}{1E3A5F}
\definecolor{pyStr}{HTML}{1B5E5A}
\definecolor{pyCmt}{HTML}{64748B}
\definecolor{pyNum}{HTML}{94A3B8}
\definecolor{pyCodeBg}{HTML}{FAFBFD}
\definecolor{pyHeaderBg}{HTML}{EEF2F7}

\lstdefinestyle{meta2py}{
  language=Python,
  basicstyle=\scriptsize\ttfamily\color{pText},
  keywordstyle=\bfseries\color{pyKw},
  stringstyle=\color{pyStr},
  commentstyle=\itshape\color{pyCmt},
  backgroundcolor=\color{pyCodeBg},
  rulecolor=\color{pNavy},
  frame=lrb,
  framerule=0.5pt,
  framesep=4pt,
  numbers=left,
  numberstyle=\tiny\ttfamily\color{pyNum},
  numbersep=7pt,
  xleftmargin=2.9em,
  framexleftmargin=\dimexpr 2.9em - 4.5pt\relax,
  xrightmargin=4.5pt,
  framexrightmargin=0pt,
  aboveskip=0pt,
  belowskip=7pt,
  breaklines=true,
  breakatwhitespace=true,
  showstringspaces=false,
  columns=flexible,
  keepspaces=true,
  tabsize=4,
  morekeywords={None,True,False,as,nonlocal,lambda},
}

\icmltitlerunning{State-Conditioned Optimization Algorithm Design with Large Language Models}
\begin{document}
\twocolumn[
\icmltitle{\texorpdfstring{From $\mathcal{A}$ to $(\mathcal{A} \mid \boldsymbol{s})$: State-Conditioned Optimization Algorithm Design \\with Large Language Models}{From A to A|s: State-Conditioned Optimization Algorithm Design with Large Language Models}}
\icmlsetsymbol{equal}{*}
\begin{icmlauthorlist}
\icmlauthor{Hao Guo}{equal,scut}
\icmlauthor{Wenjie Qiu}{equal,scut}
\icmlauthor{Yue-Jiao Gong}{scut}
\icmlauthor{Jianfeng Wang}{tyut}
\icmlauthor{Qingfu Zhang}{cityuhk}
\end{icmlauthorlist}
\icmlaffiliation{scut}{South China University of Technology, Guangzhou, China}
\icmlaffiliation{tyut}{Taiyuan University of Technology, Taiyuan, China}
\icmlaffiliation{cityuhk}{City University of Hong Kong, Hong Kong SAR, China}
\icmlcorrespondingauthor{Yue-Jiao Gong}{gongyj@scut.edu.cn}
\icmlkeywords{automated algorithm design, large language models, state-conditioned optimization, operator co-learning, reinforcement learning, black-box optimization}
\vskip 0.3in
]
\printAffiliationsAndNotice{\icmlEqualContribution}

% ============================================================================
% Abstract
% ============================================================================
\begin{abstract}
Large language models (LLMs) have reshaped automated algorithm design by evolving executable solvers %directly in code, rapidly rivaling handcrafted heuristics in 
for optimization.
Yet most existing approaches %rests on an unexamined assumption: it 
search for an unconditional algorithm $\mathcal{A}$ %with frozen search phases and budgets, 
rather than a state-conditioned algorithmic policy that adapts to the evolving optimization state $\boldsymbol{s}$.
% Under unseen landscapes, dimensions, or  budgets, static monolithic solvers overfit training regimes and turn brittle.
Such fixed, monolithic solvers may have limited adaptability to unfamiliar landscapes, dimensions, or tighter budgets. 
%conversely, neural Meta-Black-Box Optimization (MetaBBO) learns state-conditioned control but remains confined to fixed, hand-engineered operator pools.
We %rethink LLM-driven algorithm design as \emph{state-conditioned operator co-learning} and 
introduce \metasq{}, 
a bilevel framework for co-learning a compact library of search operators and a state-conditioned algorithm design policy. This moves the LLM one level higher, from designing a single solver to evolving the algorithm design space within which the policy learns to select operators, allocate budgets, and tune parameters.
Our design enables a single trained policy to tailor algorithms to individual problem instances and adapt them as the optimization state evolves, with a shared blackboard preserving search continuity across operator switches.
% shifting LLM evolution from static solvers to a compact composable operator library 
%  paired with an online reinforcement learning (RL) policy.
% The outer loop evolves pure-NumPy operators strictly under closed-loop policy evaluation, while the inner RL policy reads a shared search state to select operators, allocate evaluation-budget blocks, and tune parameters online.
%Across in-domain and unseen out-of-distribution benchmarks against 18 classical, MetaBBO, and LLM baselines, 
\metasq{} achieves the highest mean score among 19 methods on all test suites, including two zero-shot transfer benchmarks, while averaging $0.31$\,s per task at test time.
% \metasq{} ranks first among 19 methods on all test suites, including two that assess zero-shot transfer, %, widens its zero-shot lead over LLM-AAD and MetaBBO baselines, 
% while averaging $0.31$\,s per task at test time. 
These results demonstrate the potential of state conditioning to overcome the generalization limits of static LLM-generated algorithms.
\end{abstract}

% ============================================================================
% Section 1: Introduction
% ============================================================================
\section{Introduction}
\label{sec:introduction}

% 1. 从 LLM for AAD 切入：先肯定其热潮与真正突破
Large language models (LLMs) have enabled a shift from manual design of optimization algorithms to LLM-driven automated algorithm design (LLM-AAD)~\citep{romera2024mathematical,van2024llamea,liu2026systematic,lange2026shinkaevolve}.
% Large language models (LLMs) have enabled a shift from manual design of optimization algorithms to %is undergoing rapid transformation, with a growing body of representative methods emerging under the paradigm of 
% LLM-driven automated algorithm design (LLM-AAD)~\citep{romera2024mathematical,ye2024reevo,van2024llamea,pmlr-v267-zheng25o,liu2026eoh}. 
%Compared with conventional algorithm design that relies heavily on human expertise, 
The appeal of this paradigm lies in its ability to automatically generate and refine candidate algorithms in the form of executable code based on performance feedback from a set of problem instances. %data-driven and automated design process, which enables 
The resulting algorithms can surpass their manually designed counterparts, particularly in challenging black-box settings where prior knowledge is limited or unavailable.

\begin{figure}[t]
\centering
\includegraphics[width=\columnwidth]{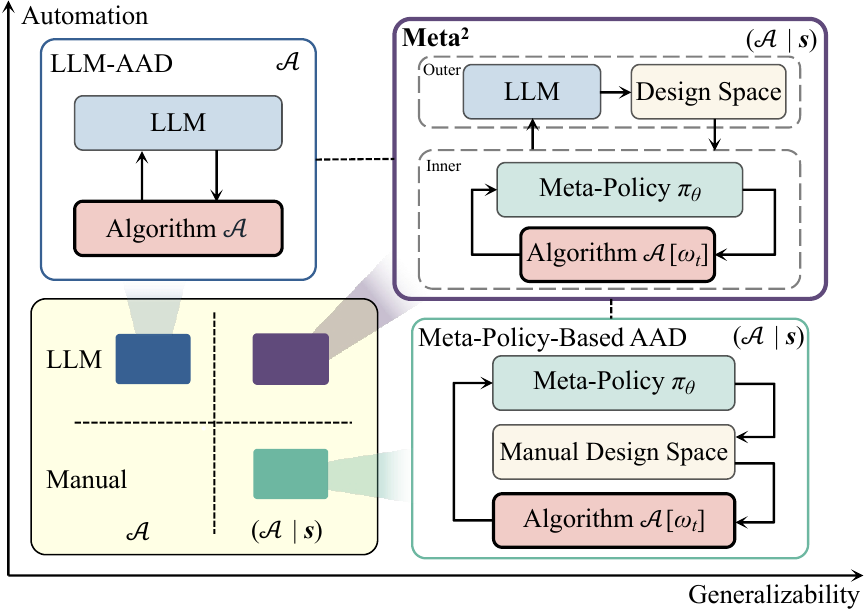}
\vspace{-6pt}
\caption{\metasq{} combines LLM-driven automation with meta-policy generalization through bilevel co-learning for state-conditioned algorithm design ($\mathcal{A}\mid s$).}
\label{fig:overview}
\end{figure}

% 2. 核心立场批判：现有 LLM-AAD 找的是无条件静态大 A，而非状态条件策略 A|s
However, performance feedback from different problem instances may favor different algorithms, making LLM-AAD sensitive to the choice of evaluation instances~\citep{han2026parametric}.
Most existing methods produce a single algorithm $\mathcal{A}$
whose design is fixed before deployment, which gives rise to a fundamental dilemma.
%this paradigm still suffers from several fundamental limitations. Most notably, the resulting algorithms $\mathcal{A}$ are not state-conditioned; rather, they are tailored to specific target problems and remain static throughout optimization, without adapting to variations in problem characteristics or optimization states $\boldsymbol{s}$.
On the one hand, if evolved over a broad range of instances,
an algorithm that performs best on average may not be optimal for each individual instance,  as indicated in the No Free Lunch principle~\citep{wolpert1997no}. % establishes that no single algorithm can be universally optimal across all problem classes. 
On the other hand, restricting evaluation to a narrow class of instances %Moreover, the lack of state conditioning inherently 
limits the generalizability of $\mathcal{A}$, necessitating costly redesign for every instance. %algorithms designed under the LLM-AAD paradigm. When deployed on unseen problems, their performance may deteriorate substantially, necessitating redesign and incurring additional time and economic costs, particularly given the substantial expense of LLM-based design.

% 3. 引回 MetaBBO 作为镜像范式：能解状态条件 A|s，但受限于人工固定算子池
A key observation for resolving this dilemma is that different problem instances may favor different algorithms, yet similar optimization states may call for similar algorithmic decisions. Beyond LLM-AAD, another line of research on meta-black-box optimization (MetaBBO) has explored automated algorithm design using lightweight models trained through meta-learning~\citep{lange2023les, li2024bridging, lange2023discovering, ma2026metabox}. We refer to this paradigm as Meta-Policy-Based AAD. Benefiting from their computational efficiency, these methods can dynamically design an algorithm $\mathcal{A}$ given the optimization state $\boldsymbol{s}$, a process we refer to as state-conditioned algorithm design $(\mathcal{A} \mid \boldsymbol{s})$. %This fundamentally shifts the design space from individual objective-function instances to optimization states $s$, 
This allows the learned design policy to be shared across diverse problem instances while adapting its decisions to each individual instance,
thereby facilitating generalization to unseen problems.
However, this paradigm also suffers from a fundamental limitation: algorithm design is constrained to a predefined space of manually specified algorithmic primitives and composition rules, thereby limiting flexibility of algorithms $\mathcal{A}$ and the degree of automation.

% 4. 我们的立场与方法：重思为状态条件算子协同学习 -> Meta^2
% The overarching goal of automated optimization algorithm design paradigms is to make the algorithm design process more efficient and cost-effective. Accordingly, automation, which reduces the reliance on manual design, and generalizability, which alleviates the need for redesign when encountering new problems, are two core properties that such paradigms seek to achieve.
% LLM-AAD and meta-learning-based approaches, however, occupy opposite ends of the spectrum with respect to these two core properties: LLM-AAD offers strong automation capabilities but limited generalizability, whereas meta-learning-based approaches exhibit strong generalizability but remain constrained in their degree of automation. 
Automation and generalizability are two core objectives toward efficient and cost-effective algorithm design. LLM-AAD and Meta-Policy-Based AAD exhibit complementary strengths in these two respects, with the former excelling in automation and the latter in generalizability~\citep{yang2025heuragenix}.
Despite their differences, both paradigms share a common hierarchical structure, where the algorithm designer (an LLM or a learned policy) sits one level above the optimizer.
Our key idea is to move the LLM one level higher, %approach is to transform existing LLM-AAD 
from designing a static algorithm $\mathcal{A}$ to designing the algorithm space of state-conditioned design $(\mathcal{A} \mid \boldsymbol{s})$. 

From this perspective, we propose $\text{Meta}^2$ (\Cref{fig:overview}), a bilevel co-learning framework %that synergizes large and small models
for state-conditioned algorithm design. The method is quite straightforward: the outer LLM evolves a library of search operators that defines the algorithm design space %a high-quality operator library, 
while the inner lightweight meta-learning model learns to select appropriate operators, allocate evaluation budgets, and configure parameters, conditioned on the current optimization state, thereby integrating the strong automation capabilities of LLM-driven design with the enhanced generalizability enabled by state-conditioned meta-learning.
In turn, the validation performance of the learned policy and its operator usage statistics guide the further evolution of the operator library. 
We organize our main contributions around four points:

% \begin{itemize}[leftmargin=1.4em, itemsep=2pt, topsep=2pt]
%     \item \textbf{State-conditioned paradigm shift ($A \to A \mid s$).}
\textbf{1) What to design?}    We identify and empirically demonstrate the generalization vulnerability of static LLM-designed algorithms $\mathcal{A}$ under bounded shifts, and reframe LLM-AAD as co-learning a compact library $\mathcal{O}$ of executable operators  with a state-conditioned algorithm design policy $\pi_\theta$. Once trained offline, the same policy can tailor optimization algorithms to different problem instances and dynamically adapt them to evolving optimization states, without further LLM calls or retraining.

    % \item \textbf{Bilevel \metasq{} co-evolutionary framework.}
\textbf{2) How to learn?}   %  We pair outer-loop all-archive Borda library evolution ($K \in [3, 5]$) and a pure-NumPy AST admission sandbox with an affine-scale-invariant shared blackboard (including spatial basin memory) and a lightweight pure-MLP Logit-Normal policy trained via floored-std GRPO over operator choice, dynamic block budgets, and continuous parameters.
We develop a bilevel co-learning mechanism that alternates between operator library evolution and state-conditioned policy learning. For each candidate library, lightweight policies are trained from scratch via a variant of GRPO~\citep{shao2024deepseekmath} to jointly learn operator selection, budget allocation, and parameter configuration. Library-level feedback guides elite selection through Borda rank aggregation based on both performance and complementarity, while operator-level feedback guides the LLM in refining, expanding, and recombining operator libraries.

    % \item \textbf{Comprehensive controlled validation.}
\textbf{3) What to share?}   We develop a unified state representation \(\boldsymbol{s}\) that captures both problem characteristics and evolving search conditions, enabling a single design policy to adapt its decisions across problem instances and throughout the optimization process. To ensure search continuity when switching between heterogeneous operators, we further introduce a shared blackboard mechanism that enables the inheritance and reuse of accumulated search knowledge, while operator-specific private memory preserves each operator’s internal state for subsequent use. 
 
\textbf{4) How well does it work?} Compared with 18 baselines spanning classical and adaptive BBO, Meta-Policy-Based AAD, and LLM-AAD, our \metasq{} ranks first in mean score on all test suites, including two that assess zero-shot transfer.
At test time, \metasq{} takes an average of only 0.31 seconds to complete an optimization run on a single CPU thread. Further analyses reveal stage-dependent operator preferences and domain-dependent performance gains from state conditioning. 
The source code is available in our \href{https://github.com/Wukong-SCUT/2027-Meta-2/tree/main}{repository}.
% \end{itemize}

%The remainder of this paper is organized as follows: Section~\ref{sec:related} reviews related work, followed by the details of \metasq{} in Section~\ref{sec:method}. Section~\ref{sec:experiments} presents experimental results and insights, while Section~\ref{sec:discussion} and Section~\ref{sec:conclusion} discuss limitations and conclude the paper.

% ============================================================================
% Section 2: Related Work
% ============================================================================
\section{Related Work}
\label{sec:related}

\subsection{LLM-Driven Automated Algorithm Design}

The powerful comprehension and generation capabilities of LLMs have given rise to LLM-AAD~\cite{chauhan2027large}. Early frameworks, such as FunSearch~\citep{romera2024mathematical} and EoH~\citep{pmlr-v235-liu24bs}, established this paradigm by designing and evolving algorithms through iterative LLM-driven generation and evaluation, with the objective of maximizing:
\begin{equation}
    J(\mathcal{A})= \mathbb{E}_{f_{i} \sim \mathcal{P}}\left[\operatorname{perf}(\mathcal{A}, f_i)\right], 
\end{equation}
i.e., designing a single algorithm $\mathcal A$ that maximizes optimization performance $\operatorname{perf}$ over the target problem distribution $\mathcal P$ consisting of problem instances $f_i$. Subsequent studies further advanced this paradigm through reflection-guided evolution in ReEvo~\citep{ye2024reevo}, complete metaheuristic generation in LLaMEA~\citep{van2024llamea}, multi-agent planning in PathWise~\citep{pmlr-v306-gungordu26a}, and other related developments~\citep{pmlr-v267-zheng25o, hu2026partition, huang2026calm, liu2026hierarchical,lange2026shinkaevolve}.

Despite these advances, most LLM-AAD methods still face challenges in generalizing across diverse problems. Recent approaches, such as EoH-S~\citep{liu2026eoh}, have explored evolving sets of complementary standalone algorithms to overcome the generalization limitations of individual algorithms. However, these approaches still tailor algorithms to specific problem instances, fundamentally limiting their generalizability~\citep{liu2026systematic}.

% However, these approaches remain fundamentally non-state-conditioned, lacking the ability to adapt their algorithmic decisions to evolving optimization states $s$, which fundamentally limits their generalizability. 

% Therefore, bridging LLM-AAD with state-conditioned algorithm design $A \mid s$ remains an important open challenge.

\subsection{Meta-Policy-Based Automated Algorithm Design}

Meta-learning offers an alternative paradigm for automated algorithm design~\cite{li2024bridging}, aiming to improve generalizability through the following optimization objective:
\begin{equation}
    J(\theta) = \mathbb{E}_{f_i \sim \mathcal{P}}\left[
    \sum_{t=0}^{T_{f_i}-1}
    \operatorname{perf}\left(
    \mathcal A [\omega_t],\, f_i
    \mid \omega_t=\pi_{\theta}(s_i^t)
    \right)\right].
\end{equation}
Specifically, the objective is to learn a meta-policy $\pi_\theta$ that makes algorithmic design decisions $\omega_t$ based on the current optimization state $s_i^t$ at each step $t$ for a given problem instance $f_i$. These state-conditioned decisions collectively form an adaptive algorithm $\mathcal A$ that maximizes optimization performance over the target problem distribution $\mathcal P$.

The key distinction is that, rather than designing algorithms for individual problem instances, this paradigm performs algorithm design over a unified state space abstracted from the target problem distribution, thereby enabling different problem instances to be represented within a common state space and fundamentally shifting the design paradigm from $\mathcal A$ to $(\mathcal A\mid \boldsymbol s)$. These paradigms have been widely adopted across various domains~\cite{shao2025knowledge,ma2026metabox,lange2023discovering, lange2023les, qiu2026learning}. 
% A representative approach in this paradigm is to formulate the algorithmic decision-making process as a Markov decision process (MDP) and employ reinforcement learning (RL) to learn the corresponding policy, 
However, despite improving generalizability, this paradigm relies more heavily than LLM-AAD on manually designed components, thereby limiting its degree of automation~\cite{qiu2026automated}.
% ============================================================================
% Section 3: Method
% ============================================================================
\section{Methodology}
\label{sec:method}

\begin{figure*}[t]
\centering
\includegraphics[width=\textwidth]{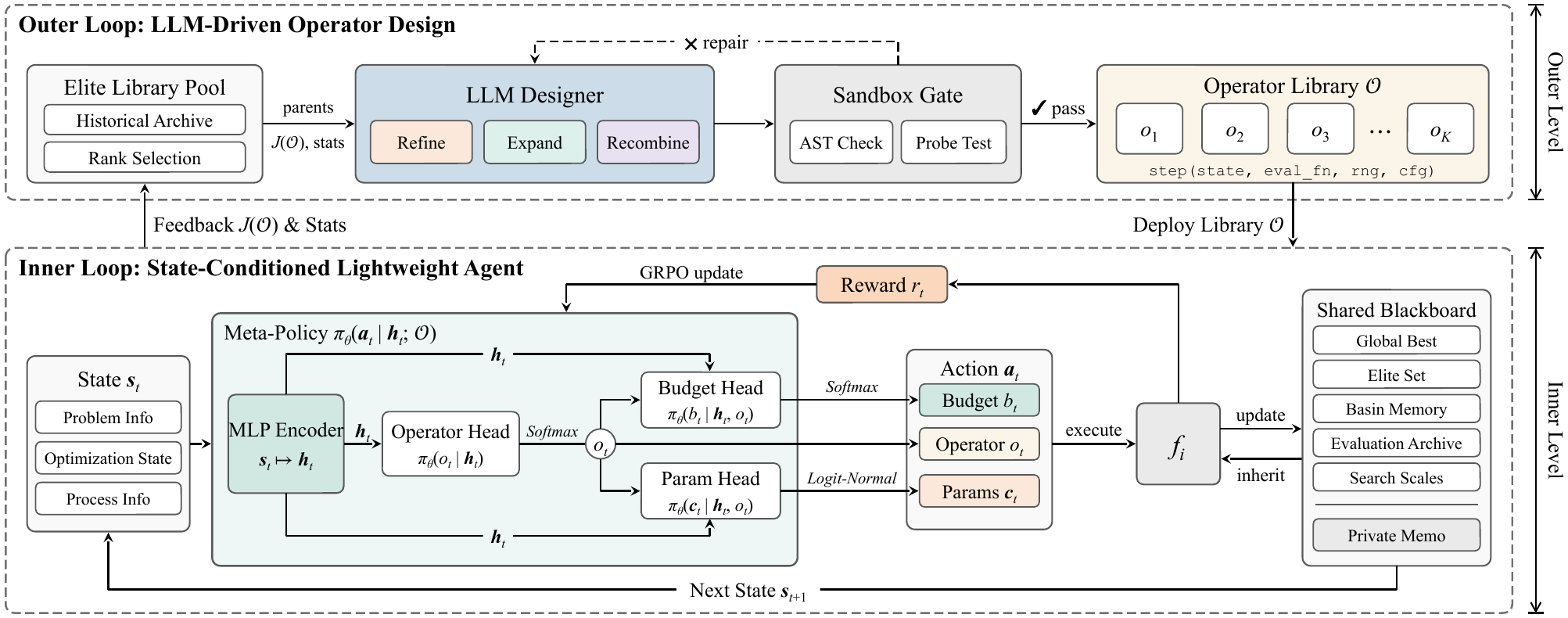}
\vspace{-6pt}
\caption{Bilevel co-learning framework of \metasq{}, coupling outer-loop LLM-driven operator library design (Outer Level) with an inner-loop state-conditioned lightweight agent featuring a meta-policy $\pi_\theta(\mathbf{a}_t \mid \mathbf{h}_t; \mathcal{O})$ and a shared blackboard (Inner Level).}
\label{fig:framework}
\end{figure*}

\subsection{Overview of \texorpdfstring{$\text{Meta}^2$}{Meta2}}
\label{sec:method-overview}

$\text{Meta}^2$ is a bilevel co-learning framework (\Cref{fig:framework}). Its outer level employs an LLM to evolve a high-quality operator library $\mathcal O$, while its inner level uses a lightweight agent $\pi_\theta$ to select an appropriate operator $o_t$ at each optimization step $t$ based on the current optimization state $s_t$ across different problem instances $f_i$. The objective of $\text{Meta}^2$ is to maximize the optimization performance $J(\mathcal{O},\theta)$ over the target problem distribution $\mathcal P$:
{\small
\begin{equation}
\begin{aligned}
& \mathcal{O}^{*} = \arg\max_{\mathcal{O}} J\big(\mathcal{O}, \theta^{*}(\mathcal{O})\big),\;\; \theta^{*}(\mathcal{O}) = \arg\max_{\theta} J(\mathcal{O}, \theta), \\
& J(\mathcal{O}, \theta) = \mathbb{E}_{f_{i} \sim \mathcal{P}}\!\left[\sum_{t=0}^{T_{f_{i}}-1} \operatorname{perf}\!\left(\mathcal{A}[o_{i}^{t}], f_{i} \mid o_{i}^{t} = \pi_{\theta}(\mathbf{s}_{i}^{t}; \mathcal{O})\right)\right].
\end{aligned}
\label{object}
\end{equation}
}
Next, we introduce the framework from the inner to the outer level, detailing the lightweight inner model, the evolution of the operator library by the outer LLM, and their joint training process and overall workflow.

\subsection{Inner Loop: State-Conditioned Lightweight Agent}
\label{sec:method-inner}

The inner-loop operator selection is formulated as a Markov decision process, which we address by training an agent through reinforcement learning.

\subsubsection{Design of the Key MDP Components}

\paragraph{State.} The state space comprises eleven features, which jointly characterize problem information, optimization states, and process information. \Cref{tab:state} summarizes these features, with further details provided in Appendix~A.2.

\begin{table}[t]
    \centering
    \caption{Semantic Summary of the Inner Agent's State Features.}
    \label{tab:state}
    \resizebox{\columnwidth}{!}{%
    \begin{tabular}{@{}ccl@{}}
        \toprule
        \textbf{State} & \textbf{Feature Index} & \textbf{Condensed Meaning} \\
        \midrule
        \multirow{2}{*}{\shortstack{Problem\\info}}
        & $1$ & Log-scaled problem dimension \\
        & $2$ & Elite-cloud coordinate anisotropy \\
        \midrule
        \multirow{6}{*}{\shortstack{Optimization\\state}}
        & $3$ & Mean log-relative elite objective gap \\
        & $4$ & Log-relative elite objective dispersion \\
        & $5$ & Log-relative gap of last-block best \\
        & $6$ & Mean normalized elite pairwise distance \\
        & $7$ & Mean distance from elites to last-block best \\
        & $8$ & Mean distance from elites to global best \\
        \midrule
        \multirow{3}{*}{\shortstack{Process\\info}}
        & $9$ & Remaining evaluation budget ratio \\
        & $10$ & Stagnation budget ratio since last improvement \\
        & $11$ & Preceding-block global-improvement indicator \\
        \bottomrule
    \end{tabular}%
    }
    \par\vspace{3pt}
    \noindent\parbox{\linewidth}{\scriptsize
    Detailed calculations of these features are provided in Appendix~A.2.}
\end{table}

\paragraph{Action.}
The action $\mathbf{a}_t$ consists of three components:
\begin{equation}
    \mathbf{a}_t = (o_t, b_t, \mathbf{c}_t)
\end{equation}
where $o_t$ denotes an explicit and executable search rule, implemented as an interpretable search program that generates new candidate solutions based on the shared search state and can be independently invoked under a specified execution budget $b_t$ and hyperparameter configuration $\mathbf{c}_t$.
\paragraph{Reward.}
The reward $r_t$ is defined as follows:
\begin{equation}
\begin{aligned}
    J_t &= (1-\lambda)\frac{\Delta_t}{\Delta_{\max}}
    + \lambda\frac{\log(1+\Delta_t)}
    {\log(1+\Delta_{\max})}, \\
    r_t &= \max(0, J_t - J_{t-1}),
\end{aligned}
\label{eq:traj-score}
\end{equation}
where $\Delta_{\max}=f_{\mathrm{ref}}-f^*$ and
$\Delta_t=\operatorname{clip}(f_{\mathrm{ref}}-\hat{f}_t,
0,\Delta_{\max})$.
Here, $f_{\mathrm{ref}}$ denotes a randomly sampled reference objective value for scale calibration, $\hat{f}_t$ is the best objective value obtained so far, and $f^*$ is the oracle optimal value of the problem instance. The coefficient $\lambda$ balances the linear and logarithmic components.
The logarithmic component amplifies small initial improvements, while the linear component preserves alignment with the final evaluation metric $J_{f_i}$.

% The stepwise training reward $r_t$ for decision block $t \in \{0, \dots, T-1\}$ is defined via a shaped progress potential $\tilde{J}_t$:
% \begin{equation}
% \begin{aligned}
%     \tilde{J}_t &= (1-\lambda)\frac{\Delta_t}{\Delta_{\max}}
%     + \lambda\frac{\log(1+\Delta_t)}
%     {\log(1+\Delta_{\max})}, \\
%     r_t &= \max(0,\, \tilde{J}_{t+1} - \tilde{J}_t),
% \end{aligned}
% \label{eq:traj-score}
% \end{equation}
% where $\Delta_{\max}=\max(0,\, f_{\mathrm{ref}}-f^*)$ and
% $\Delta_t=\operatorname{clip}(f_{\mathrm{ref}}-\hat{f}_t,\, 0,\, \Delta_{\max})$ ($\tilde{J}_t = 1$ if $\Delta_{\max}=0$), with $\tilde{J}_0$ evaluated on the cold-start incumbent $\hat{f}_0$ and $\tilde{J}_{t+1}$ after executing block $t$.
% Here, $f_{\mathrm{ref}}$ denotes a fixed 100-sample random-search reference objective value, $\hat{f}_t$ is the incumbent objective value before block $t$, $f^*$ is the task optimum on $\mathcal{F}_{\mathrm{train}}$, and $\lambda = 0.35$.
% Because $\hat{f}_t$ is non-increasing, the episode return telescopes to net post-cold-start shaped progress $R = \sum_{t=0}^{T-1} r_t = \tilde{J}_T - \tilde{J}_0$.
% Although the $\log(1+\cdot)$ term depends on the training task's raw scale, it is applied solely on the fixed-scale source suite $\mathcal{F}_{\mathrm{train}}$ to amplify early progress; validation uses purely linear terminal progress (Eq.~\eqref{eq:val-score}), and test-time inference observes only the log-IQR FLA state $\mathbf{s}_t$ (Appendix~\ref{app:fla}) and shared blackboard (Appendix~\ref{app:blackboard}), preserving positive-affine invariance.

\subsubsection{Network Design}
To enable efficient decision-making during optimization, we develop a lightweight policy network $\pi_\theta$ consisting of a shared MLP encoder and three decision heads.

The shared encoder maps the input state $\mathbf{s}_t$ into a latent 
representation $\mathbf{h}_t$ through an MLP. The resulting representation is shared across 
three decision heads organized in a two-stage hierarchical policy. In the first stage, the operator head selects an operator $o_t$ conditioned on $\mathbf{h}_t$. In the second 
stage, two parallel heads, both conditioned on $\mathbf{h}_t$ and $o_t$, independently determine the execution budget $b_t$ and continuous hyperparameters $\mathbf{c}_t$. Specifically, 
the budget head employs an operator-specific linear layer followed by softmax, while the parameter head uses independent linear layers to parameterize a Logit-Normal distribution 
for each tunable hyperparameter. Accordingly, the joint policy factorizes as
\begin{equation}
\begin{aligned}
    \pi_\theta(\mathbf{a}_t\mid\mathbf{h}_t;\mathcal O)
    ={}& \pi_\theta(o_t\mid\mathbf{h}_t) \\
    & \cdot \pi_\theta(b_t\mid\mathbf{h}_t,o_t)
    \cdot \pi_\theta(\mathbf{c}_t\mid\mathbf{h}_t,o_t).
\end{aligned}
\label{eq:factorized-policy}
\end{equation}
\Cref{fig:framework} illustrates the network architecture, with further implementation details provided in Appendix~A.3.

\subsection{Outer Loop: LLM-Driven Operator Design}
\label{sec:method-outer}

The outer loop uses inner-agent feedback to evolve a high-quality operator library via an LLM.

\paragraph{Feedback Mechanism} We first construct a target problem set $\mathcal F$ to instantiate the problem distribution $\mathcal P$, and partition it into training, validation, and test sets, denoted by $\mathcal F_\text{train}$, $\mathcal F_\text{val}$, and $\mathcal F_\text{test}$, respectively. 
Each candidate operator library $\mathcal O$ is evaluated by independently training $N_{\mathrm{agent}}$ fresh inner agents on $\mathcal F_{\mathrm{train}}$. Each problem $f_i$ in $\mathcal F_\text{val}$ is assigned a linear score $J_{f_i}$ based on its final best objective value $\hat{f}_{i,T}$:
\begin{equation}
    J_{f_i} =\operatorname{clip}\left(\frac{f_{i,\mathrm{ref}}-\hat{f}_{i,T}}{f_{i,\mathrm{ref}}-f_i^*},\,0,\,1\right).
    \label{eq:val-score}
\end{equation}
The score $J(\mathcal{O})$ of each $\mathcal{O}$ is calculated as the mean $J_{f_i}$ across all problems in $\mathcal F_\text{val}$, averaged over multiple random-seed training runs of $N_{\mathrm{agent}}$ fresh inner agents. During validation, the system also records operator selection statistics and other execution metrics. Together with validation scores $J(\mathcal{O})$, these data are incorporated into the LLM prompt as structured context. Further details are in Appendix~B.

\paragraph{Operator Library Evolution Mechanism}
% Since the outer loop evolves operator libraries, each compact library of $K \in [3, 5]$ distinct operators constitutes an individual in the evolutionary process.
Since the outer loop evolves operator libraries, each library of $K$ operators constitutes an individual in the evolutionary process.

The LLM first initializes $N_{\mathrm{init}}$ candidate operator libraries, which are subsequently evaluated to obtain their respective $J(\mathcal O)$.
To promote both overall performance and complementarity among libraries, we adopt a greedy selection strategy based on Borda rank aggregation~\citep{viappiani2015characterization}. Specifically, we first retain the highest-scoring library and subsequently rank the remaining candidates according to two criteria: their overall validation performance and their marginal coverage gain. The latter measures the average improvement a candidate provides over the best performance of the selected libraries on each validation instance. At each step, the candidate with the smallest sum of ranks is selected until an elite population of $N_{\mathrm{elite}}$ libraries is formed.

The resulting diversity-preserving elite population then serves as the basis for evolving the next generation of operator libraries.
First, rank-based weights $w_r$ are assigned to the performance-ranked elite population to determine the parent selection probabilities:
$w_{r} \propto {1}/({r+1+N_{\mathrm{elite}}}).$
Here, $r \in \{0, \dots, N_{\mathrm{elite}}-1\}$ denotes the rank index of each operator library. Subsequently, one of the following three strategies is randomly selected with equal probability to generate a new operator library: (a) \textbf{Refine:} Select an operator library $\mathcal O$ as the parent and refine one of its constituent operators. (b) \textbf{Expand:} Select a parent library and expand it by introducing a new operator, replacing the lowest-ranked operator if the library is already at capacity. (c) \textbf{Recombine:} Perform crossover between two parent libraries to select complementary and high-performing operators while discarding redundant or ineffective ones. New operators may also be generated to address gaps in the parent libraries.

Each successfully evaluated candidate library is added to a historical archive containing all previously evaluated libraries. The elite population $\mathcal{E}$ is then reconstructed from the entire archive using the aforementioned selection mechanism, allowing previously excluded libraries to re-enter the population. The process is repeated for $G$ generations, after which the best-performing operator library $\mathcal{O}^*$ is selected.

% \paragraph{Two-Stage Retraining and Zero-Shot Deployment.}
% During \textbf{Stage~1}, each of the 220 candidate libraries runs 3 lightweight RL epochs to rank the pool cheaply.
% Once evolution finishes, \textbf{Stage~2} selects the single top-ranked library $\mathcal{L}^* \in \mathcal{P}$ and retrains a fresh policy $\pi_{\theta^*}$ from scratch for 20 offline epochs under the same Dr.\,GRPO objective ($\eta = 10^{-3}$), requiring no additional LLM queries.
% At test time, $(\mathcal{L}^*, \pi_{\theta^*})$ is frozen and deployed directly onto unseen distributions, dimensions, and budgets with zero LLM queries and zero fine-tuning.

\subsection{Inner–Outer Loop Operator Collaboration}
\label{sec:method-blackboard}

This section presents the key mechanisms that enable seamless collaboration between the outer-loop generation of diverse operators and their inner-loop selection and execution.

\paragraph{Operator Representation and Admission Mechanism.}
Each operator follows a unified execution interface \texttt{step(state, eval\_fn, rng, cfg)}, including the current optimization state \texttt{state}, function evaluation proxy \texttt{eval\_fn}, random number generator \texttt{rng}, and hyperparameters \texttt{cfg}. It also includes explicit annotations specifying the operator's design rationale and the types and value ranges of its tunable hyperparameters.
Operators generated from this standardized template undergo Abstract Syntax Tree (AST)-based static analysis and isolated execution tests in a sandbox environment to identify potential syntactic and logical errors. Only operators that pass both checks are registered as valid operators; otherwise, the LLM attempts to repair them before revalidation. These standardization mechanisms enable the LLM to generate and refine diverse operator mechanisms while ensuring their seamless integration and direct invocation by the inner agent.

\paragraph{Shared Blackboard Mechanism.}
When switching among heterogeneous operators, the inner agent may encounter incompatible internal states, potentially requiring cold starts. Therefore, it is essential to determine what information should be exposed and inherited across operators to maintain optimization continuity. To address this issue, we introduce a shared blackboard mechanism.

The blackboard serves as a shared information interface, collectively maintained by all operators across decision blocks. It stores five types of shared information: the global best solution, an elite solution set, a spatial basin memory of distinct block-end optima, a historical evaluation archive, and dimension-wise search scales (Appendix~A.1). All information is normalized and can be mapped back to the original search space of each objective function, enabling different operators to inherit and reuse these essential optimization states across heterogeneous functions and operators. Additionally, each operator stores its internal state in a private memo, allowing it to resume from that state when reinvoked.

% All information is normalized to $[0,1]^D$ and mapped back to the original search space of each objective function, enabling different operators to inherit and reuse these essential optimization states across heterogeneous functions and operators. Additionally, operator-specific states are maintained in private memos, allowing each operator to restore its relevant internal information upon subsequent invocations during optimization.

% Importantly, operators are solely responsible for search and are therefore only exposed to optimization-related information. Global progress information, such as the remaining budget ratio, is deliberately withheld. This design explicitly reserves operator switching and scheduling for the inner agent, preventing the LLM from designing operators that autonomously adjust their behavior based on global progress information.

\subsection{Inner–Outer Co-Learning and Workflow}
As formulated in Eq.~\ref{object}, $\text{Meta}^2$ requires both a high-quality operator library and an effective operator selection policy, thereby necessitating collaborative learning between the inner and outer loops. Specifically, this learning process alternates between the inner and outer loops.

The inner agent is trained using a variant of Group Relative Policy Optimization (GRPO)~\citep{shao2024deepseekmath}.
For each training instance $f_i$, we sample $H$ trajectories from the same initial state and compute their advantages as
$\hat{A}_k=(R_k-\mu)/\max(\sigma,\sigma_{\mathrm{floor}})$,
where $R_k$ is the cumulative reward of trajectory $k$, and $\mu$ and $\sigma$ are the group mean and standard deviation, respectively.

The agent is updated by minimizing the entropy-regularized clipped surrogate loss
\begin{equation}
\mathcal{L}_{\mathrm{in}}(\theta)
= -\mathbb{E}_{k,t}\big[
\min\{\rho_{k,t}\hat{A}_k,
\bar{\rho}_{k,t}\hat{A}_k\}
+c_{\mathrm{ent}}\mathcal{H}_{k,t}\big],
\label{eq:inner-loss}
\end{equation}
where $\bar{\rho}_{k,t}=\operatorname{clip}(\rho_{k,t},
1-\epsilon,1+\epsilon)$ and $c_{\mathrm{ent}}$ weights the discrete entropy bonus $\mathcal{H}_{k,t}$.
The surrogate ratio $\rho_{k,t}$ combines the operator and budget probability ratios with the geometric mean of the active parameter density ratios to balance gradient contributions across heterogeneous operators.
We average over steps per trajectory, then equally across trajectories.
Further details are in Appendices~A.3--A.4.

% During outer-loop evolution, we independently train
% $N_{\mathrm{agent}}$ inner agents for $E_1$ epochs on each candidate library $\mathcal O$.
% Their validation scores and operator usage statistics guide subsequent library evolution.
% The best-performing library $\mathcal O^*$ is then selected, and a fresh inner agent is trained for $E_2$ epochs with prioritized level replay (PLR)~\citep{jiang2021prioritized} to obtain the final policy $\pi_{\theta^*}$.
% No further LLM calls are required after library selection, and the policy remains frozen during inference.

For each candidate operator library $\mathcal O$ generated by the outer LLM, the inner agent undergoes $N_{\mathrm{agent}}$ independent training runs of $m$ epochs. The resulting policies are then evaluated on the validation set $\mathcal F_\text{val}$, with their performance scores and relevant statistics recorded to guide operator library evolution. After $G$ generations of outer-loop evolution, the best-performing library $\mathcal O^*$ is selected. The inner agent is then trained from scratch on $\mathcal O^*$ for $M$ epochs to obtain the final policy $\pi_\theta$.
During inference, the frozen inner agent operates without further LLM calls or outer-loop evolution.

The inference workflow of $\text{Meta}^2$ is as follows: For a new problem instance $f_i$, the inner agent $\pi_{\theta^*}$ selects an operator $o_0$ from the evolved library $\mathcal{O}^*$ based on the initial state $\mathbf{s}_0$, together with its execution budget $b_0$ and corresponding parameters $\mathbf{c}_0$. The selected operator then performs optimization and updates the current state. Based on the updated state, the agent selects the next operator, with search information transferred between successive operators through the shared blackboard mechanism. This process repeats until budget exhaustion, returning the best solution found.
% ============================================================================
% Section 4: Experiments
% ============================================================================
\section{Experiments}
\label{sec:experiments}

% Our experimental study is organized around the following key aspects:
% \begin{itemize}
%     \item \textbf{RQ1:} Do algorithms $A$ generated by LLM-AAD suffer from limited generalizability, and can Meta$^2$'s state-conditioned $A \mid s$ paradigm alleviate this limitation?
%     \item \textbf{RQ2:} How effective is Meta$^2$ in terms of optimization performance?
%     \item \textbf{RQ3:} What are the token consumption and runtime overheads of Meta$^2$?
%     \item \textbf{RQ4:} How does Meta$^2$ evolve throughout the co-learning process?
%     \item \textbf{RQ5:} What are the respective roles of the different components in Meta$^2$?
% \end{itemize}

% \textbf{RQ1:} Do algorithms $A$ generated by LLM-AAD suffer from limited generalizability, and can Meta$^2$'s state-conditioned $A \mid s$ paradigm alleviate this limitation?
% \textbf{RQ2:} How does inner-loop RL training stability affect operator collapse and zero-shot generalization?
% \textbf{RQ3:} How does the learned policy allocate evolved operators and dynamic budget blocks across search stages and unseen landscapes?
% \textbf{RQ4:} How does \metasq{} compare in LLM token consumption under an aligned evolution budget?
% \textbf{RQ5:} What is the test-time inference latency of \metasq{} relative to classical, neural, and LLM-designed baselines across each benchmark?

\subsection{Experimental Setup}
\label{sec:exp-setup}

\paragraph{Benchmark Settings.}
All Meta-Policy- and LLM-based methods are trained or evolved exclusively on the official Diverse-BBO training suite~\citep{wang2026instance}, comprising 160 continuous minimization tasks across $D \in \{2, 5, 10\}$ with evaluation budgets $B = 2000D$ FEs.
Within \metasq{}, these 160 tasks are partitioned into 120 training tasks $\mathcal{F}_{\mathrm{train}}$ and 40 validation tasks $\mathcal{F}_{\mathrm{val}}$.
The test problems fall into two categories. The in-domain set comprises $55$ held-out problems from Diverse-BBO. The out-of-domain (OOD) set consists of two real-world benchmarks, including Protein-Docking~\citep{hwang2010protein} with $280$ tasks of $D=12$ at $1{,}000$ FEs per task and HPO-B~\citep{arango2021hpob} with $86$ hyperparameter optimization tasks spanning $D\in[2,18]$ at $500$ FEs per task.

\paragraph{Algorithm Settings.}
We compare \metasq{} under identical FE budgets (except SMAC; see Appendix~C.1) against 18 baselines spanning four paradigms, listed with citations in \Cref{tab:main}: three classical algorithms, five adaptive algorithms, five Meta-Policy-Based AAD, and five LLM-AAD baselines. All algorithms are configured and trained under a unified protocol to ensure fair comparisons. Further details are provided in Appendix~C.
% All MetaBBO-RL baselines are uniformly retrained from scratch on all 160 \textsc{Diverse-BBO} tasks for 100 epochs, totaling $16{,}000$ episodes, under MetaBox-v2~\citep{ma2026metabox} with dimension-bucketed batching and scale-safe normalization, then evaluated over 5 test seeds.
% All LLM-AAD baselines are evolved on \textsc{Diverse-BBO} with \texttt{gpt-6.1-sol} under an aligned 220-candidate budget matching \metasq{}'s $20 + 200$ libraries; for 10-solver EoH-S, each member is evolved and tested at $B/10$ FEs so the portfolio matches total budget $B$.
% To capture synthesis variance, all LLM-AAD baselines and \metasq{} average $3$ independent evolution replicates across $5$ test seeds, yielding $15$ runs per suite, and complete all tasks with zero faults and zero budget shortfalls.
% Full configurations appear in \Cref{tab:baselines} of Appendix~\ref{app:runtime}, including SMAC's official $500$-FE cap on \textsc{Diverse-BBO} and \textsc{HPO-B} versus $1{,}000$ FEs on \textsc{Protein-docking}.

\paragraph{Evaluation Metrics.}
Each test run evaluates every benchmark problem across five test seeds (with LLM-based methods additionally repeated across independent evolution runs; see Appendix~C.1). For each run $s$ on a benchmark comprising $N$ problems, we compute the normalized score as
\begin{equation}
\label{eq:norm-score}
S_s = 1 - \frac{1}{N}\sum_{i=1}^{N}
\frac{f_{i,s}-f_{\min,i}}{f_{\max,i}-f_{\min,i}},
\end{equation}
where $f_{i,s}$ denotes the final best objective value on problem $i$, and $f_{\min,i}$ and $f_{\max,i}$ are the minimum and maximum objective values across all 19 methods and test runs. We report the mean and standard deviation across test runs, with higher scores indicating better performance.
% For each suite and task $i \in \{1, \dots, N\}$, let $f_{\min,i}$ and $f_{\max,i}$ be the minimum and maximum terminal objective values attained across all 19 methods and test seeds. The per-seed normalized suite score is
% \begin{equation}
% \label{eq:norm-score}
% S = 1 - \frac{1}{N}\sum_{i=1}^{N} \frac{f_i - f_{\min,i}}{f_{\max,i} - f_{\min,i}} \in [0, 1],
% \end{equation}
% where higher is better. For the ablation and backbone evaluations in \Cref{fig:ablation} and \Cref{tab:llm-ablation}, $(f_{\min,i}, f_{\max,i})$ remain frozen to this 19-method anchor pool without post-hoc clipping so scores stay linearly comparable. We report $\text{Mean} \pm \text{Std}$, suite rank \textbf{Rk}, unweighted 3-suite \textbf{Mean}, and average rank \textbf{Avg.\,Rk}, complemented by omnibus Friedman tests and Holm--Bonferroni-corrected two-sided paired Wilcoxon signed-rank tests in \Cref{tab:wilcoxon}. To avoid pose-level pseudo-replication on \textsc{Protein-docking}, we aggregate the 10 starting poses of each complex into $N{=}28$ independent complexes, yielding $169$ independent problem units overall.

\subsection{\textbf{RQ1:} Can \metasq{} mitigate the generalization vulnerability of LLM-AAD?}
\label{sec:exp-rq1}

\begin{figure}[t]
\centering
\includegraphics[width=\columnwidth]{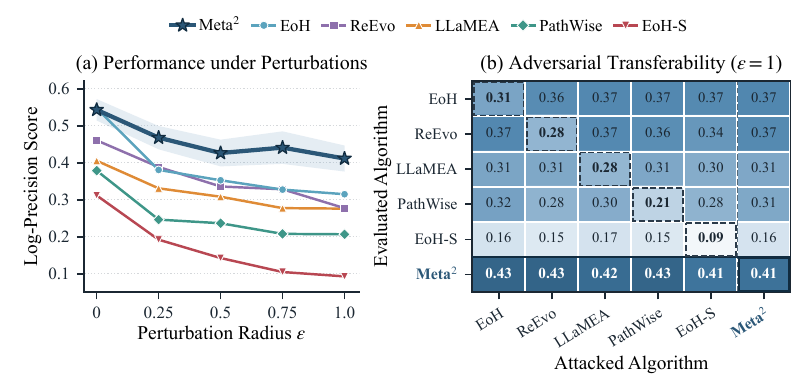}
\vspace{-8pt}
\caption{\metasq{} consistently outperforms baselines across attack strengths (a) and cross-algorithm adversarial sets (b), demonstrating its effectiveness in mitigating generalization vulnerability.}
\label{fig:rq1-adversarial}
\end{figure}

% \paragraph{Adversarial Protocol and Fair-Wrapper Control.}
To investigate the generalization vulnerability of LLM-AAD, we conduct a series of adversarial experiments~\citep{geisler2022generalization,lu2023roco} on 16 BBOB-10D functions~\citep{hansen2021coco}.
For each algorithm and perturbation radius $\varepsilon$, a black-box adversary searches for the worst-case problem transformation while preserving the underlying landscape topology.
These transformations include optimum shifts, signed coordinate permutations, search-space rescaling, and positive affine transformations of objective values.
Further details are in Appendix~D.

\Cref{fig:rq1-adversarial}a shows how performance degrades as the perturbation radius $\varepsilon$ increases, as measured by the log-precision score (higher is better) defined in Appendix~D. Although EoH and \metasq{} perform comparably without perturbations, \metasq{} outperforms all baselines at every perturbation radius, providing initial evidence of its superior generalizability.

\Cref{fig:rq1-adversarial}b further examines adversarial transferability at $\varepsilon=1$. Each entry $(i,j)$ reports the performance of algorithm $i$ on adversarial instances generated against algorithm $j$. \metasq{} achieves the highest score across all six adversarial sets, further demonstrating its effectiveness in mitigating the generalization vulnerability of LLM-AAD.

\subsection{\textbf{RQ2:} What is the performance of \metasq{}?}

\begin{table*}[t]
\centering
\caption{
Algorithm performance comparison. \textbf{Bold} and \underline{underlined} values indicate the best and second-best results per column, respectively.
}
\label{tab:main}
\vspace{-4pt}
\footnotesize
\setlength{\tabcolsep}{4.65pt}
\setlength{\aboverulesep}{0.9pt}
\setlength{\belowrulesep}{1.1pt}
\renewcommand{\arraystretch}{0.89}
\begin{tabular}{@{}cl >{\hspace{2pt}}cc<{\hspace{2pt}} >{\hspace{2pt}}cc<{\hspace{2pt}} >{\hspace{2pt}}cc<{\hspace{2pt}} >{\hspace{2pt}}cc@{}}
\toprule
 & & \multicolumn{2}{c}{\textbf{Meta Test (In-Domain)}} & \multicolumn{4}{c}{\textbf{Meta Generalization (Zero-Shot OOD)}} & \multicolumn{2}{@{\hspace{2pt}}c@{}}{\textbf{Overall}} \\
\cmidrule(lr){3-4} \cmidrule(lr){5-8} \cmidrule(l){9-10}
 & & \multicolumn{2}{c}{\textbf{Diverse-BBO}} & \multicolumn{2}{c}{\textbf{Protein-Docking}} & \multicolumn{2}{c}{\textbf{HPO-B}} & \multicolumn{2}{@{\hspace{2pt}}c@{}}{\textbf{3 Suites}} \\[-2.4pt]
 & & \multicolumn{2}{c}{\fontsize{6.2}{6.8}\selectfont $D\!\in\!\{2,5,10\},\,2000D$ FEs} & \multicolumn{2}{c}{\fontsize{6.2}{6.8}\selectfont $D\!=\!12,\,1000$ FEs} & \multicolumn{2}{c}{\fontsize{6.2}{6.8}\selectfont $D\!\in\![2,18],\,500$ FEs} & \multicolumn{2}{@{\hspace{2pt}}c@{}}{\fontsize{6.2}{6.8}\selectfont Unweighted} \\
\cmidrule(lr){3-4} \cmidrule(lr){5-6} \cmidrule(lr){7-8} \cmidrule(l){9-10}
Cat. & Method & Mean$\uparrow\!\pm\!$Std & Rk & Mean$\uparrow\!\pm\!$Std & Rk & Mean$\uparrow\!\pm\!$Std & Rk & Mean$\uparrow$ & Avg.\,Rk$\downarrow$ \\
\midrule
\multirow{3}{*}{\rotatebox[origin=c]{90}{\fontsize{5.6}{6.2}\selectfont\shortstack{\textbf{Classical}\\\textbf{Algorithm}}}} & RS {\scriptsize(Random Search)} & 0.4358\,{\scriptsize$\pm$0.032} & 19 & 0.3637\,{\scriptsize$\pm$0.005} & 19 & 0.5994\,{\scriptsize$\pm$0.005} & 16 & 0.4663 & 18.00 \\
 & PSO\,{\scriptsize\citep{kennedy1995particle}} & 0.6601\,{\scriptsize$\pm$0.012} & 17 & 0.8432\,{\scriptsize$\pm$0.007} & 15 & 0.6804\,{\scriptsize$\pm$0.031} & 12 & 0.7279 & 14.67 \\
 & DE\,{\scriptsize\citep{storn1997differential}} & 0.7993\,{\scriptsize$\pm$0.030} & 9 & 0.7191\,{\scriptsize$\pm$0.007} & 17 & 0.4184\,{\scriptsize$\pm$0.011} & 19 & 0.6456 & 15.00 \\
\midrule
\multirow{5}{*}{\rotatebox[origin=c]{90}{\fontsize{6.0}{6.6}\selectfont\shortstack{\textbf{Adaptive}\\\textbf{Algorithm}}}} & SHADE\,{\scriptsize\citep{tanabe2013success}} & 0.7668\,{\scriptsize$\pm$0.010} & 11 & 0.9863\,{\scriptsize$\pm$0.002} & 4 & 0.6303\,{\scriptsize$\pm$0.015} & 13 & 0.7945 & 9.33 \\
 & MadDE\,{\scriptsize\citep{biswas2021improving}} & 0.8427\,{\scriptsize$\pm$0.010} & 8 & 0.9755\,{\scriptsize$\pm$0.003} & 7 & 0.7375\,{\scriptsize$\pm$0.009} & 5 & 0.8519 & 6.67 \\
 & sep-CMA-ES\,{\scriptsize\citep{ros2008simple}} & 0.6802\,{\scriptsize$\pm$0.023} & 16 & 0.9678\,{\scriptsize$\pm$0.004} & 9 & 0.5822\,{\scriptsize$\pm$0.011} & 17 & 0.7434 & 14.00 \\
 & ipop-CMA-ES\,{\scriptsize\citep{auger2005restart}} & 0.7785\,{\scriptsize$\pm$0.024} & 10 & 0.9819\,{\scriptsize$\pm$0.005} & 6 & 0.7002\,{\scriptsize$\pm$0.016} & 9 & 0.8202 & 8.33 \\
 & SMAC\,{\scriptsize\citep{lindauer2022smac3}} & 0.6396\,{\scriptsize$\pm$0.017} & 18 & \underline{0.9913}\,{\scriptsize$\pm$0.002} & \underline{2} & 0.7602\,{\scriptsize$\pm$0.018} & 4 & 0.7970 & 8.00 \\
\midrule
\multirow{5}{*}{%
    \rotatebox[origin=c]{90}{%
        \fontsize{6.0}{6.6}\selectfont
        \textbf{\shortstack[c]{Meta-Policy-\\Based AAD}}%
    }%
} & DE-DDQN\,{\scriptsize\citep{sharma2019deep}} & 0.7573\,{\scriptsize$\pm$0.030} & 12 & 0.3834\,{\scriptsize$\pm$0.018} & 18 & 0.5198\,{\scriptsize$\pm$0.007} & 18 & 0.5535 & 16.00 \\
 & LES\,{\scriptsize\citep{lange2023les}} & 0.7129\,{\scriptsize$\pm$0.033} & 14 & 0.9461\,{\scriptsize$\pm$0.005} & 11 & 0.6102\,{\scriptsize$\pm$0.034} & 15 & 0.7564 & 13.33 \\
 & RL-DAS\,{\scriptsize\citep{guo2024deep}} & 0.8670\,{\scriptsize$\pm$0.012} & 6 & 0.9499\,{\scriptsize$\pm$0.002} & 10 & \textbf{0.8034}\,{\scriptsize$\pm$0.013} & \textbf{1} & \underline{0.8734} & 5.67 \\
 & SYMBOL\,{\scriptsize\citep{chen2024symbol}} & 0.6854\,{\scriptsize$\pm$0.008} & 15 & 0.7773\,{\scriptsize$\pm$0.016} & 16 & 0.7374\,{\scriptsize$\pm$0.022} & 6 & 0.7334 & 12.33 \\
 & ConfigX\,{\scriptsize\citep{guo2025configx}} & 0.7257\,{\scriptsize$\pm$0.009} & 13 & 0.9838\,{\scriptsize$\pm$0.002} & 5 & \underline{0.7819}\,{\scriptsize$\pm$0.010} & \underline{2} & 0.8304 & 6.67 \\
\midrule
\multirow{5}{*}{\rotatebox[origin=c]{90}{\fontsize{6.0}{6.6}\selectfont\textbf{LLM-AAD}}} & EoH\,{\scriptsize\citep{pmlr-v235-liu24bs}} & 0.8786\,{\scriptsize$\pm$0.019} & 3 & 0.9167\,{\scriptsize$\pm$0.045} & 13 & 0.6258\,{\scriptsize$\pm$0.056} & 14 & 0.8070 & 10.00 \\
 & ReEvo\,{\scriptsize\citep{ye2024reevo}} & 0.8734\,{\scriptsize$\pm$0.016} & 5 & 0.9876\,{\scriptsize$\pm$0.007} & 3 & 0.7048\,{\scriptsize$\pm$0.038} & 8 & 0.8553 & \underline{5.33} \\
 & LLaMEA\,{\scriptsize\citep{van2024llamea}} & \underline{0.8947}\,{\scriptsize$\pm$0.011} & \underline{2} & 0.8499\,{\scriptsize$\pm$0.080} & 14 & 0.7169\,{\scriptsize$\pm$0.043} & 7 & 0.8205 & 7.67 \\
 & EoH-S\,{\scriptsize\citep{liu2026eoh}} & 0.8739\,{\scriptsize$\pm$0.013} & 4 & 0.9403\,{\scriptsize$\pm$0.014} & 12 & 0.6924\,{\scriptsize$\pm$0.040} & 10 & 0.8355 & 8.67 \\
 & PathWise\,{\scriptsize\citep{pmlr-v306-gungordu26a}} & 0.8608\,{\scriptsize$\pm$0.013} & 7 & 0.9689\,{\scriptsize$\pm$0.017} & 8 & 0.6886\,{\scriptsize$\pm$0.017} & 11 & 0.8394 & 8.67 \\
\midrule
\rowcolor{blue!6} \multicolumn{1}{@{}>{\columncolor{blue!6}[0pt][\tabcolsep]}c}{{\fontsize{6.5}{7.0}\selectfont\textbf{Ours}}} & \textbf{\metasq{}} & \textbf{0.9092}\,{\scriptsize$\pm$0.010} & \textbf{1} & \textbf{0.9932}\,{\scriptsize$\pm$0.002} & \textbf{1} & 0.7678\,{\scriptsize$\pm$0.035} & 3 & \textbf{0.8901} & \multicolumn{1}{>{\columncolor{blue!6}[\tabcolsep][0pt]}c@{}}{\textbf{1.67}} \\
\bottomrule
\end{tabular}
\end{table*}

As shown in \Cref{tab:main}, \metasq{} achieves the highest mean score among 19 algorithms on all benchmarks, suggesting that LLM-driven algorithm design can surpass manual design in optimization performance. Moreover, \metasq{} significantly outperforms four of the five LLM-AAD baselines on the in-domain benchmark and all five on both OOD benchmarks (Appendix~C.2), further highlighting the potential of state-conditioned optimization algorithm design with LLMs.

\subsection{\textbf{RQ3:} What is the cost of \metasq{}?}
\label{sec:exp-tokens}

\begin{table}[t]
\centering
\caption{\texttt{gpt-6.1-sol} average token usage and uncached API costs for LLM-AAD and \metasq{} during Diverse-BBO training.}
\label{tab:tokens}
\footnotesize
\setlength{\tabcolsep}{3.1pt}
\renewcommand{\arraystretch}{1.12}
\begin{tabular}{@{}l c c c c c@{}}
\toprule
Method & Calls & In\,/\,Out\,(M) & Total\,(M)$\downarrow$ & Cost$\downarrow$ & Mean Score$\uparrow$ \\
\midrule
EoH & 221 & 1.01\,/\,0.69 & \textbf{1.70} & \textbf{\$8.91} & 0.8070 \\
ReEvo & 366 & 2.73\,/\,1.03 & 3.76 & \$15.74 & \underline{0.8553} \\
LLaMEA & 220 & 2.19\,/\,2.28 & 4.47 & \$27.16 & 0.8205 \\
EoH-S & 223 & 1.02\,/\,0.86 & 1.88 & \$10.61 & 0.8355 \\
PathWise & 419 & 7.95\,/\,1.36 & 9.30 & \$29.46 & 0.8394 \\
\midrule
\rowcolor{blue!6} \textbf{\metasq{}} & 243 & 2.42\,/\,0.96 & 3.38 & \$14.48 & \textbf{0.8901} \\
\bottomrule
\end{tabular}
\end{table}

\begin{figure}[t]
\centering
\includegraphics[width=\columnwidth]{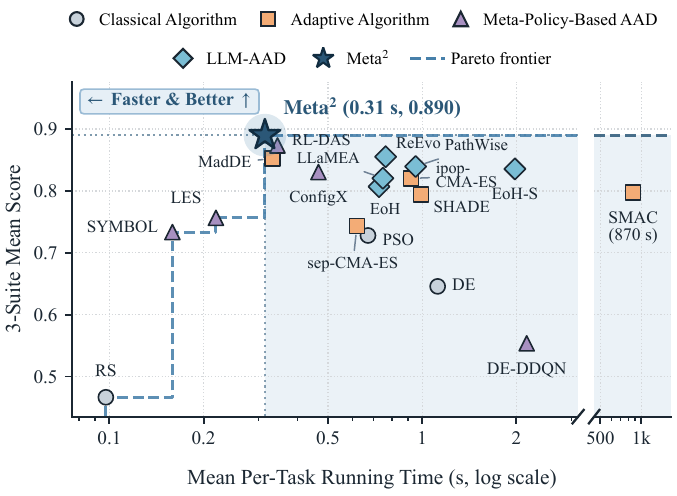}
\vspace{-6pt}
\caption{
Test performance vs. runtime across 19 algorithms. \metasq{} achieves a highly competitive trade-off.}
\label{fig:runtime}
\end{figure}

\paragraph{Token and API Overhead.}
\Cref{tab:tokens} compares average token usage and uncached API costs under a common budget using \texttt{gpt-6.1-sol}.
\metasq{} achieves the highest mean score across all three benchmarks at a mid-range API cost of \$14.48.
This cost efficiency stems from incremental operator library updates that avoid regenerating complete algorithms and the elimination of further LLM calls once $\mathcal O^*$ is selected.
Over $70\%$ of its tokens are inputs conveying operator performance and other feedback, yielding substantial savings given that output tokens cost five times as much as input tokens.
In contrast, LLaMEA spends over half its tokens regenerating complete solvers, while PathWise's multi-turn interactions consume nearly three times as many tokens as \metasq{}. Both incur substantially higher costs.

% \Cref{tab:tokens} compares 3-run average token usage and uncached API cost under the aligned 220-candidate \textsc{Diverse-BBO} budget using \texttt{gpt-6.1-sol}.
% \metasq{} achieves the highest 3-suite accuracy at a mid-range API cost of $\$14.48$ per run, spending less than the strongest static baselines ReEvo, LLaMEA, and PathWise while costing moderately more than the lower-scoring EoH and EoH-S.
% Two design choices keep API expenditure controlled despite rich telemetry feedback, which is critical because output tokens are priced five times higher than input tokens: incremental library edits reuse proven operator IDs instead of regenerating full solver programs from scratch, and Stage~2 RL retraining requires zero LLM calls.
% Consequently, over $70\%$ of \metasq{}'s token volume consists of compact prompt telemetry rather than costly code output, whereas LLaMEA rewrites complete solvers with over half of its tokens in output and PathWise accumulates multi-turn trajectories that nearly triple total token usage.

\paragraph{Runtime Overhead.}
During training, \metasq{} incurs additional computational costs by training an inner agent for each candidate operator library, requiring about $56$ times as many rollouts as LLM-AAD baselines. Nevertheless, the entire training process takes only $6.2$ hours on average using $120$ threads on an AMD EPYC 9745 CPU. This one-time training cost can be amortized across subsequent zero-shot deployments without further LLM calls.

As shown in \Cref{fig:runtime}, under identical single-threaded CPU settings, \metasq{} averages $0.314$\,s per task during inference, achieving $2.3\times$--$6.3\times$ speedups over all five LLM-AAD baselines. Moreover, \metasq{} lies on the performance--runtime Pareto frontier, strictly dominating 15 of the 18 baselines, demonstrating its competitive balance between optimization performance and computational efficiency.

\subsection{\textbf{RQ4:} How effective is co-learning in \metasq{}?}
\label{sec:exp-colearning}

\begin{figure}[t]
\centering
\includegraphics[width=\columnwidth]{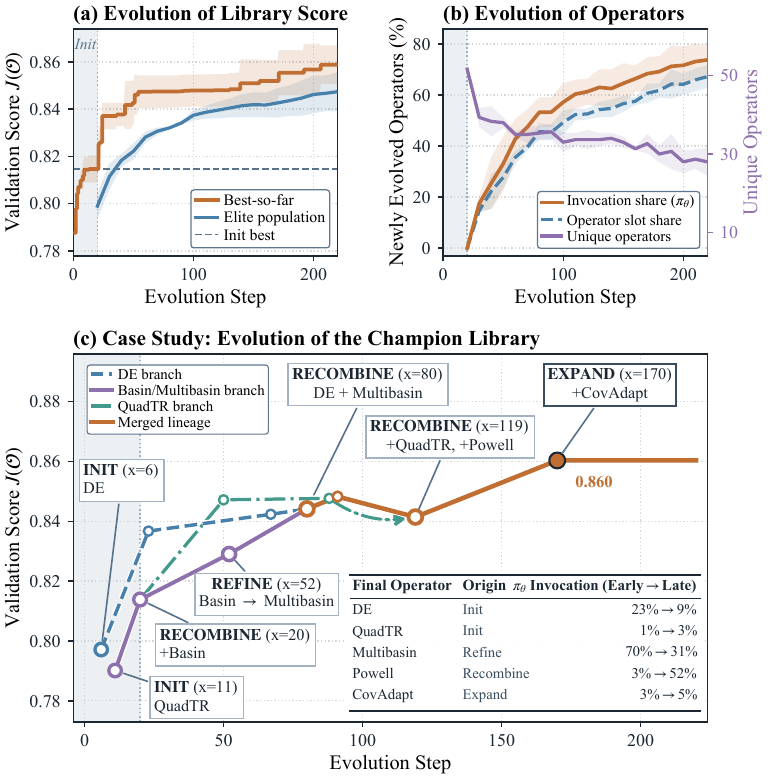}
\vspace{-4pt}
\caption{Co-learning in \metasq{} illustrated through (a) the evolution of operator library scores, (b) the evolution of operators, and (c) a representative case study.}
\label{fig:evolution}
\end{figure}

\Cref{fig:evolution} illustrates the co-learning dynamics between the outer LLM and the inner policy $\pi_\theta$.
As shown in \Cref{fig:evolution}a, the validation score of the best-so-far operator library $\mathcal O$ increases from $0.815$ to $0.859$ during training, while the mean elite population score rises from $0.799$ to $0.847$, demonstrating consistent population-level improvements.

% More importantly, \Cref{fig:evolution}b shows that newly evolved operators consistently account for a larger share of invocations (orange) than of operator slots in the elite population (blue), reaching $73.8\%$ and $67.2\%$, respectively, by the end of evolution.
% Meanwhile, the mean number of unique operators (purple) decreases from $51.7$ to $28.0$.
% These results suggest that the inner agent preferentially selects newly evolved operators as the outer loop refines the operator libraries.

More importantly, \Cref{fig:evolution}b shows that newly evolved operators consistently account for a larger share of invocations (orange) than of operator slots (blue), reaching $73.8\%$ and $67.2\%$, respectively, by the end of evolution.
Meanwhile, the mean number of unique operators across the elite libraries (purple) decreases from $51.7$ to $28.0$.
These results suggest that the inner agent favors newly evolved operators, while the outer loop increasingly reuses promising operators across elite libraries while preserving diverse combinations.

\Cref{fig:evolution}c traces the evolution of the best-performing operator library $\mathcal O^*$ in a representative run and the changes in each operator's invocation share by the inner agent, further illustrating the effectiveness of co-learning (Appendix~E).

\subsection{\textbf{RQ5:} How does each key component contribute to \metasq{}'s performance?}
\label{sec:exp-ablation}

\begin{figure}[t]
\centering
\includegraphics[width=\columnwidth]{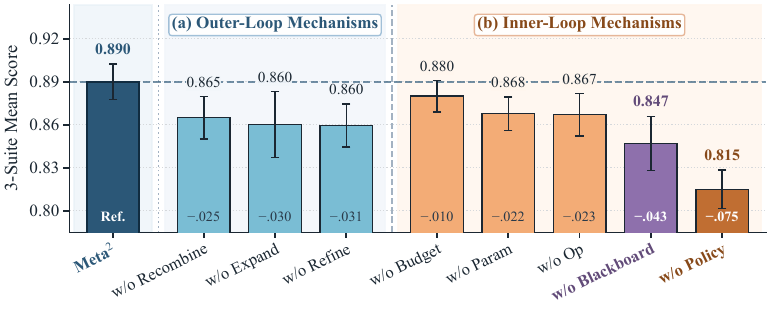}\par
\vspace{-4pt}
\caption{Ablation study of \metasq{} covering (a) outer-loop mechanisms (evolution strategies) and (b) inner-loop mechanisms (policy heads and shared blackboard).}
\label{fig:ablation}
\end{figure}

We ablate key components of both the outer and inner loops of \metasq{} and vary its LLM backbone under the same experimental settings as in \Cref{tab:main}.

\paragraph{Ablation of Outer-Loop Mechanisms.}
\Cref{fig:ablation}a compares \metasq{} with variants re-evolved by removing one strategy at a time.
Each removal causes a comparable decline in the 3-suite mean score, highlighting the complementary roles of the three strategies.
Without \emph{Refine}, promising operators remain underdeveloped. Without \emph{Expand}, libraries risk stagnation as weak operators persist. Without \emph{Recombine}, complementary operators from distinct evolutionary branches cannot be integrated into a single library.

\paragraph{Ablation of Inner-Loop Mechanisms.}
\Cref{fig:ablation}b examines the contributions of the shared blackboard and the three decision heads of the policy $\pi_\theta$.
Disabling all three heads at test time (\emph{w/o Policy}) causes the largest decline in the 3-suite mean score ($0.075$), confirming that an evolved operator library alone cannot replace state-conditioned scheduling.
Re-evolving the library without cross-operator state sharing (\emph{w/o Blackboard}) yields the second-largest decline, suggesting that private memos alone cannot prevent cold starts during operator switching.
Both \emph{w/o Op} and \emph{w/o Param} incur more than twice the performance loss of \emph{w/o Budget}, highlighting the greater importance of operator selection and parameter tuning.

\begin{table}[t]
\centering
\caption{Performance and Cost Across Different LLM Backbones.}
\label{tab:llm-ablation}
\vspace{-4pt}
\scriptsize
\setlength{\tabcolsep}{3.0pt}
\renewcommand{\arraystretch}{1.10}
\begin{tabular}{@{}l cccc r@{}}
\toprule
Method / Backbone & Diverse & Protein & HPO-B & Mean Score$\uparrow$ & Cost$\downarrow$ \\
\midrule
\shortstack[l]{PathWise\\[-1.5pt]{\tiny\texttt{gpt-6.1-sol} (med)}} &
  \shortstack{0.8608\\[-1.5pt]{\tiny$\pm$0.013}} &
  \shortstack{0.9689\\[-1.5pt]{\tiny$\pm$0.017}} &
  \shortstack{0.6886\\[-1.5pt]{\tiny$\pm$0.017}} &
  \raisebox{2.8pt}{0.8394} &
  \shortstack[r]{\$29.46\\[-1.5pt]{\tiny 9.30M}} \\[1.5pt]
\shortstack[l]{ReEvo\\[-1.5pt]{\tiny\texttt{gpt-6.1-sol} (med)}} &
  \shortstack{0.8734\\[-1.5pt]{\tiny$\pm$0.016}} &
  \shortstack{0.9876\\[-1.5pt]{\tiny$\pm$0.007}} &
  \shortstack{0.7048\\[-1.5pt]{\tiny$\pm$0.038}} &
  \raisebox{2.8pt}{0.8553} &
  \shortstack[r]{\$15.74\\[-1.5pt]{\tiny 3.76M}} \\
\midrule
\rowcolor{blue!6}
\shortstack[l]{\textbf{\metasq{}}\\[-1.5pt]{\tiny\texttt{gpt-6.1-sol} (med)}} &
  \shortstack{\textbf{0.9092}\\[-1.5pt]{\tiny$\pm$0.010}} &
  \shortstack{\textbf{0.9932}\\[-1.5pt]{\tiny$\pm$0.002}} &
  \shortstack{0.7678\\[-1.5pt]{\tiny$\pm$0.035}} &
  \raisebox{2.8pt}{\textbf{0.8901}} &
  \shortstack[r]{\$14.48\\[-1.5pt]{\tiny 3.38M}} \\[1.5pt]
\rowcolor{blue!6}
\shortstack[l]{\textbf{\metasq{}}\\[-1.5pt]{\tiny\texttt{deepseek-flash} (low)}} &
  \shortstack{0.8792\\[-1.5pt]{\tiny$\pm$0.019}} &
  \shortstack{0.9871\\[-1.5pt]{\tiny$\pm$0.003}} &
  \shortstack{\textbf{0.7783}\\[-1.5pt]{\tiny$\pm$0.034}} &
  \raisebox{2.8pt}{0.8815} &
  \shortstack[r]{\textbf{\$4.97}\\[-1.5pt]{\tiny 6.27M}} \\[1.5pt]
\rowcolor{blue!6}
\shortstack[l]{\textbf{\metasq{}}\\[-1.5pt]{\tiny\texttt{glm-5.3} (med)}} &
  \shortstack{0.8854\\[-1.5pt]{\tiny$\pm$0.015}} &
  \shortstack{0.9817\\[-1.5pt]{\tiny$\pm$0.012}} &
  \shortstack{0.7649\\[-1.5pt]{\tiny$\pm$0.042}} &
  \raisebox{2.8pt}{0.8773} &
  \shortstack[r]{\$17.89\\[-1.5pt]{\tiny 6.11M}} \\
\bottomrule
\end{tabular}
\end{table}

\paragraph{Ablation of LLM Backbone.}
To assess backbone dependence, we replace \texttt{gpt-6.1-sol} with \texttt{deepseek-flash} and \texttt{glm-5.3} under the same training protocol (\Cref{tab:llm-ablation}).
Both alternatives exhibit a modest decline of approximately $0.01$ in the overall mean score with higher variance, while matching or slightly outperforming \texttt{gpt-6.1-sol} on HPO-B.
Nevertheless, both surpass the strongest \texttt{gpt-6.1-sol}-driven static baselines, ReEvo and PathWise, demonstrating the robustness of \metasq{} across backbones.
This robustness may stem from inner-loop RL adapting operator selection, parameters, and budgets to each evolved library.
Despite consuming more reasoning tokens, \texttt{deepseek-flash} reduces API costs by $65.7\%$, offering a cost-effective alternative.

\section{Conclusion}
\label{sec:conclusion}

We propose \metasq{}, a bilevel co-learning framework that integrates Meta-Policy-Based AAD with LLM-AAD to enable state-conditioned optimization algorithm design $(\mathcal{A}\mid\boldsymbol{s})$.
Through a series of carefully designed mechanisms, the outer LLM and inner meta-policy collaboratively evolve the operator library and learn state-conditioned decision-making.
Extensive experiments demonstrate that \metasq{} achieves superior optimization performance, while maintaining competitive computational and economic costs.
Further analyses of co-learning dynamics and component-wise ablations provide insights into the effectiveness of this paradigm.
Overall, \metasq{} offers a promising direction for simultaneously advancing automation and generalizability in AAD.

% \section*{Impact Statement}
% This paper presents work whose goal is to advance the field of Machine Learning. By reframing LLM-driven algorithm design as co-learning composable operators with a state-conditioned policy, \metasq{} provides a transparent and inspectable route to automated optimizer discovery. There are many potential societal consequences of our work, none of which we feel must be specifically highlighted here.

\bibliography{ref}
\bibliographystyle{icml2026}
\end{document}